\documentclass[11pt]{article}

\usepackage[margin=1in]{geometry}
\usepackage[T1]{fontenc}
\usepackage[utf8]{inputenc}
\usepackage{microtype}
\usepackage{amsmath,amssymb}
\usepackage{booktabs}
\usepackage{graphicx}
\usepackage{xcolor}
\usepackage{caption}
\usepackage{enumitem}
\usepackage[hidelinks]{hyperref}

\title{\textbf{Style, Not Capability: Question-Type Invariance Reveals What Distillation Transfers}}
\author{
Jiawei Xin\\
Independent Researcher\\
ORCID: 0009-0007-9343-5642\\
\texttt{galaxyxjw@outlook.com}
\and
Minjie Chen\\
PetroChina Southwest Oil \& Gasfield Company\\
ORCID: 0000-0002-8270-5762\\
\texttt{1269736732@qq.com}
}
\date{}

\begin{document}
\maketitle

\begin{abstract}
Domain-specific distillation often regenerates a teacher's answers with a stronger model, reporting the resulting score gains as capability gains. We show that this interpretation can be misleading. Using a full-data $2\times2\times2$ provenance ablation (SFT background $\times$ chain-of-thought source $\times$ final-answer source; 8 cells, 7{,}999 training rows each) on Qwen3.5-9B, with 64{,}000 generations scored by four LLM judges, two of which produced the training corpora (249{,}200 valid judgments), we find that the gain is driven primarily by output format rather than reasoning capability. Regenerated answers contain markdown in 97.0\% of training rows versus 0.0\% for original answers; students inherit this deterministically (95.9--98.1\% vs.\ 0.0\% in thinking mode). A classifier recovers the answer source with AUC 1.000 after removing length and 0.999 on a length-matched subsample, so the fingerprint is format, not verbosity. Crucially, the effect is invariant to question type: it is as large on factoid questions requiring no reasoning as on reasoning questions, and it vanishes entirely without thinking. A direct intervention confirms the mechanism: stripping markdown markers while preserving every character of prose collapses one judge's measured effect from $+0.192$ to $+0.005$, while two other judges are essentially unaffected. By scoring dimension, the gain is largest on completeness and professionalism and smallest on faithfulness, where the corpus producer reports five times the others' effect; claim-level verification confirms a modest factual-grounding gain independent of formatting. We conclude with a reporting protocol: stratify by question type and decoding mode, report answer length and formatting, and avoid relying on a single judge from the model family that produced the distillation data.
\end{abstract}

\section{Introduction}

A common practice in domain-specific supervised fine-tuning (SFT) is to regenerate chain-of-thought (CoT) traces and final answers with a stronger teacher, train a student on the regenerated corpus, and report the resulting score gain as improved capability. Two assumptions typically remain unexamined: that regenerated data differ from original data in substance rather than surface form, and that automatic LLM judges isolate substantive differences.

We test both assumptions in a controlled setting where the provenance of every training row is known. Our factorial design crosses three binary factors: SFT background (original vs.\ regenerated no-CoT data), CoT source (original vs.\ regenerated), and final-answer source (original vs.\ regenerated). DeepSeek-V4.1 produced the original corpus and Qwen3.8-Max produced the regenerated corpus; both also serve among our four judges, enabling bidirectional measurement of judge-side provenance effects.

Our main findings are as follows:

\begin{enumerate}[leftmargin=*,itemsep=3pt]
\item \textbf{Provenance transfers format deterministically.} Among the 3{,}157 CoT training rows, regenerated final answers contain markdown markers in 97.0\% of cases versus 0.0\% for original answers. Students inherit this distribution almost exactly: in thinking mode, regenerated-answer cells emit markdown in 95.9--98.1\% of responses versus 0.0\% for original-answer cells.
\item \textbf{The fingerprint is format, not verbosity.} A logistic classifier trained on stylistic features recovers the answer source with AUC 1.000 after length removal via rate normalization and 0.999 on a length-matched subsample, whereas length alone achieves AUC 0.772.
\item \textbf{Question-type invariance rules out a reasoning-capability reading.} Across all four judges, the answer-source effect is as large on the 385 factoid questions (requiring no reasoning) as on the 615 reasoning questions, whereas genuine reasoning gains should concentrate on reasoning items.
\item \textbf{The gain depends on decoding mode.} All answer-source and CoT-source effects vanish in non-thinking mode, where output format instead tracks the no-CoT SFT background subset.
\item \textbf{Judges disagree by more than a factor of two, in predictable ways.} Across the four judges, the answer-source effect spans $+0.131$, $+0.204$, $+0.199$, and $+0.292$. On the intervention subset, stripping markdown markers collapses the original-corpus producer's estimate from $+0.192$ to $+0.005$ while leaving the other two tested judges essentially unchanged.
\end{enumerate}

This study provides a provenance-controlled testbed, a question-type invariance diagnostic separating style transfer from reasoning gains, evidence that formatting differences in distillation corpora translate into inflated capability claims under LLM-as-a-judge evaluation, and a reporting protocol for distillation benchmarks.

\section{Experimental setup}

\subsection{Provenance design}

Each of the eight cells trains on the same 7{,}999 rows, differing only in which provenance version is used. The corpus comprises 3{,}157 CoT rows, 2{,}313 no-CoT factoid rows, and 2{,}529 no-CoT reasoning rows. The SFT background factor selects original versus regenerated no-CoT rows; the CoT-source and answer-source factors independently select original versus regenerated CoT traces and final answers for the CoT rows (Table~\ref{tab:design}).

\begin{table}[t]
\centering
\small
\caption{The $2\times2\times2$ provenance design. \emph{O} denotes data generated by
DeepSeek-V4.1 and \emph{R} denotes data regenerated by Qwen3.8-Max.}
\label{tab:design}
\begin{tabular}{llll}
\toprule
Cell & SFT background & CoT source & Answer source \\
\midrule
\texttt{s0\_oo} & original & O & O \\
\texttt{s0\_ro} & original & R & O \\
\texttt{s0\_or} & original & O & R \\
\texttt{s0\_rr} & original & R & R \\
\texttt{s1\_oo} & regenerated & O & O \\
\texttt{s1\_ro} & regenerated & R & O \\
\texttt{s1\_or} & regenerated & O & R \\
\texttt{s1\_rr} & regenerated & R & R \\
\bottomrule
\end{tabular}
\end{table}

\subsection{Training and decoding}

\begin{figure}[t]
\centering
\includegraphics[width=\textwidth]{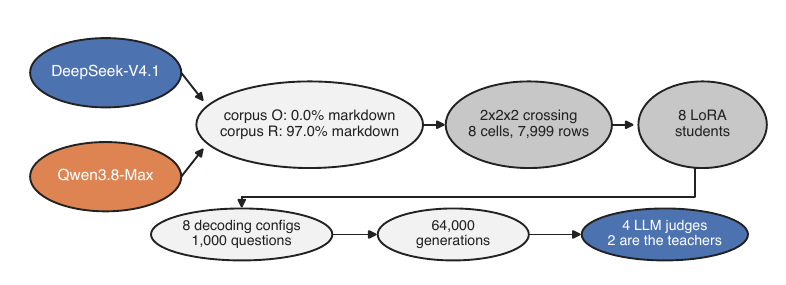}
\caption{Provenance design and evaluation pipeline. Two teachers produce the original and
regenerated corpora; three factors cross into eight cells; each cell trains a separate LoRA
student evaluated under eight decoding conditions by four judges, two of which produced the
corpora.}
\label{fig:pipeline}
\end{figure}

All cells fine-tune Qwen3.5-9B with LoRA ($r=16$, $\alpha=32$, all linear layers, vision encoder and aligner frozen) in \texttt{bfloat16}, using an 8{,}192-token limit, two epochs, seed 42, effective batch size 16, and a cosine learning-rate schedule peaking at $5\times10^{-5}$ with 5\% warmup. All checkpoints are evaluated at global step 1{,}000.

Each cell is evaluated on the same 1{,}000 test questions (385 factoid, 615 reasoning) under eight decoding configurations, yielding $8\times8\times1{,}000=64{,}000$ generations (Figure~\ref{fig:pipeline}). Five configurations use thinking mode and three use non-thinking mode, varying in temperature, presence penalty, and token budget (Appendix~\ref{app:prompts}, Table~\ref{tab:decode}).

\subsection{Judges and metrics}

\begin{table}[t]
\centering
\small
\caption{Truncation rate (share of generations hitting the output token budget) and mean answer
length in characters, per cell and decoding mode. Truncated generations are excluded from judging
and counted as failures only where an all-1{,}000 denominator is stated.}
\label{tab:trunc}
\begin{tabular}{lcccc}
\toprule
 & \multicolumn{2}{c}{thinking} & \multicolumn{2}{c}{non-thinking} \\
Cell & truncated & length & truncated & length \\
\midrule
\texttt{s0\_oo} & 2.88\% & 303 & 2.43\% & 1704 \\
\texttt{s0\_ro} & 3.88\% & 689 & 3.37\% & 2103 \\
\texttt{s0\_or} & 3.02\% & 1391 & 2.30\% & 1649 \\
\texttt{s0\_rr} & 3.20\% & 1321 & 3.00\% & 1917 \\
\texttt{s1\_oo} & 2.80\% & 305 & 0.20\% & 818 \\
\texttt{s1\_ro} & 4.42\% & 854 & 0.53\% & 995 \\
\texttt{s1\_or} & 2.96\% & 1334 & 0.20\% & 815 \\
\texttt{s1\_rr} & 2.94\% & 1307 & 0.37\% & 930 \\
\bottomrule
\end{tabular}
\end{table}

Four judges score every generation: DeepSeek-V4.1-Flash-1017, Qwen3.8-Max, Qwen4-Max, and Kimi-K3.1-Pro. Each receives only the question, source passage, and final answer; CoT traces are stripped and no reference answer is supplied. Scores thus reflect each judge's direct evaluation against the source passage, matching standard reference-free settings where stylistic preferences can enter the score. Each response receives four integer ratings from 1 to 5 (\emph{faithfulness}, \emph{correctness}, \emph{completeness}, and \emph{professionalism}) plus an \emph{overall} score as our primary metric.

Generations hitting the output budget are excluded from judging and counted as failures in the all-1{,}000 denominator; all reported means and proportions are computed over judged responses, so truncated outputs never enter 1--5 means as zeros. In thinking mode, truncation ranges from 2.8\% to 4.4\% and is slightly lower for regenerated answers (3.03\%) than original ones (3.50\%, Table~\ref{tab:trunc}), so truncation does not confound the answer-source contrast despite regenerated answers being 2.5 times longer. Of 249{,}292 remaining judge calls, 249{,}200 returned valid scores (99.96\%). As a baseline, we also score the unadapted Qwen3.5-9B model across four conditions with one judge (4{,}000 judgments, analyzed separately). It scores 2.16 on official thinking, 2.14 and 1.95 on general and reasoning non-thinking, and 2.24 on non-thinking $T=0$, versus 2.36 averaged across the eight fine-tuned cells under the same judge, confirming that fine-tuning improves over the base model.

\section{RQ1: What does provenance transfer?}

\subsection{A triple dissociation}

Table~\ref{tab:main} reports the three main effects, pooled over the five thinking and three non-thinking conditions respectively and paired by question.

\begin{table}[t]
\centering
\small
\caption{Main effects on the overall score (1--5), paired by question, with 95\% confidence
intervals in parentheses. Each entry is the mean difference between factor levels averaged across
the other two factors and conditions. Questions are indexed by condition, question type, and item
ID, ensuring strict within-question pairing.}
\label{tab:main}
\begin{tabular}{llcccc}
\toprule
Mode & Factor & DeepSeek & Qwen3.8 & Qwen4 & Kimi \\
\midrule
thinking & SFT background & $+0.013$ & $+0.007$ & $+0.004$ & $+0.002$ \\
         &                & $(0.013)$ & $(0.012)$ & $(0.011)$ & $(0.012)$ \\
thinking & answer source & $+0.131$ & $+0.292$ & $+0.204$ & $+0.199$ \\
         &                & $(0.016)$ & $(0.014)$ & $(0.014)$ & $(0.014)$ \\
thinking & CoT source    & $+0.064$ & $+0.067$ & $+0.079$ & $+0.086$ \\
         &                & $(0.015)$ & $(0.014)$ & $(0.013)$ & $(0.014)$ \\
\midrule
non-thinking & SFT background & $+0.185$ & $+0.254$ & $+0.257$ & $+0.236$ \\
             &                & $(0.020)$ & $(0.018)$ & $(0.018)$ & $(0.018)$ \\
non-thinking & answer source & $-0.007$ & $-0.002$ & $+0.001$ & $-0.002$ \\
             &                & $(0.016)$ & $(0.015)$ & $(0.014)$ & $(0.014)$ \\
non-thinking & CoT source    & $-0.014$ & $-0.000$ & $-0.004$ & $-0.002$ \\
             &                & $(0.017)$ & $(0.015)$ & $(0.014)$ & $(0.014)$ \\
\bottomrule
\end{tabular}
\end{table}

\begin{figure}[t]
\centering
\includegraphics[width=\textwidth]{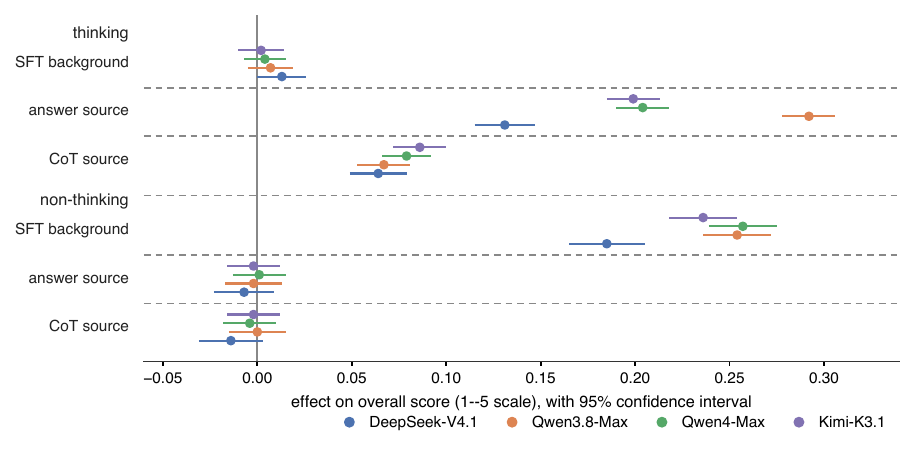}
\caption{Main effects by decoding mode and judge, with 95\% confidence intervals. The
answer-source effect appears only in thinking mode and the SFT-background effect only in
non-thinking mode. Judges agree on which effects are non-zero and diverge mainly on the
answer-source magnitude, where the regenerated-corpus producer reports over twice the gain of the
original-corpus producer.}
\label{fig:effects}
\end{figure}

Three patterns hold across all four judges: the SFT background matters only in non-thinking mode, the answer source matters only in thinking mode, and the CoT source produces a modest, consistent effect in thinking mode and zero otherwise. Rather than a single unified ``provenance effect,'' the impact depends jointly on which data subset was regenerated and how the model is decoded (Figure~\ref{fig:effects}).

\subsection{Question-type invariance}

A key question is whether the answer-source effect reflects genuine reasoning improvement. If regenerated answers taught stronger reasoning, gains should concentrate on reasoning questions rather than simple factual retrieval. Table~\ref{tab:invariance} shows that they do not.

\begin{table}[t]
\centering
\small
\caption{Answer-source and CoT-source effects in thinking mode, stratified by question type.
The answer-source effect is as large on factoid questions, which require no reasoning, as on
reasoning questions.}
\label{tab:invariance}
\begin{tabular}{llcccc}
\toprule
Factor & Question type & DeepSeek & Qwen3.8 & Qwen4 & Kimi \\
\midrule
answer source & reasoning (615) & $+0.114$ & $+0.311$ & $+0.201$ & $+0.195$ \\
              & factoid (385)    & $+0.158$ & $+0.261$ & $+0.209$ & $+0.204$ \\
\midrule
CoT source    & reasoning (615) & $+0.073$ & $+0.077$ & $+0.092$ & $+0.099$ \\
              & factoid (385)    & $+0.050$ & $+0.050$ & $+0.058$ & $+0.065$ \\
\bottomrule
\end{tabular}
\end{table}

This invariance provides direct evidence against a reasoning-capability interpretation: an effect of comparable magnitude on non-reasoning factoid questions points instead to a question-agnostic property transferred across all responses.

\subsection{The transferred property is output format}

Table~\ref{tab:format} identifies this property. In the 3{,}157 CoT training rows, 97.0\% of regenerated final answers contain markdown markers versus 0.0\% of original answers. Students inherit this contrast almost identically in thinking mode, where outputs follow the CoT subset, whereas in non-thinking mode outputs follow the no-CoT subset and only SFT background drives markdown usage.

\begin{table}[t]
\centering
\small
\caption{Proportion of answers containing at least one markdown marker (heading, bold span,
bullet, or numbered item), with mean answer length in characters in parentheses.}
\label{tab:format}
\begin{tabular}{llcc}
\toprule
Condition & Dominant formatting factor & Low level & High level \\
\midrule
training rows with CoT & answer source & 0.0\% (388) & 97.0\% (2{,}625) \\
training rows without CoT & SFT background & 33.4\% (774) & 77.2\% (1{,}334) \\
\midrule
student, thinking & answer source & 0.0\% (310) & 97.0\% (1{,}369) \\
student, non-thinking & SFT background & 25.0\% (611) & 70.9\% (741) \\
\bottomrule
\end{tabular}
\end{table}

\begin{figure}[t]
\centering
\includegraphics[width=\textwidth]{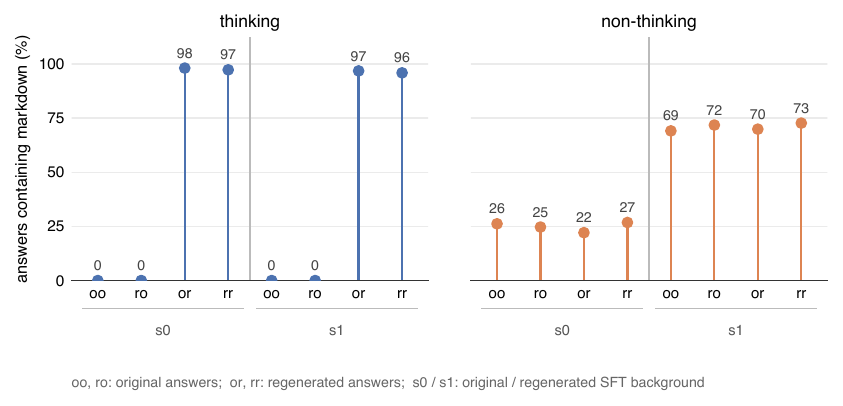}
\caption{Proportion of student answers containing at least one markdown marker, by cell and
decoding mode. In thinking mode, answer source splits cells into 0\% versus 97\%; in non-thinking
mode, the split tracks SFT background.}
\label{fig:format}
\end{figure}

In thinking mode, the two non-dominant factors shift markdown rates by at most 2.2 percentage points (95.9--98.1\% across regenerated-answer cells), while answer source shifts them from 0.0\% to 97.0\%. In non-thinking mode, answer source moves the rate by at most about 1 point within each background level, while SFT background shifts it from 25.0\% to 70.9\%. Each decoding mode thus inherits the formatting distribution of its matching training subset (Figure~\ref{fig:format}).

\subsection{Provenance attribution}

To separate structural formatting from verbosity, we train a logistic regression classifier to predict the answer source from 29 stylistic features, split by question so no question appears in both training and test sets (Table~\ref{tab:attribution}).

\begin{table}[t]
\centering
\small
\caption{Classification performance for recovering answer source from stylistic features.
95\% confidence intervals are bootstrapped over questions.}
\label{tab:attribution}
\begin{tabular}{llcc}
\toprule
Condition & Features & AUC & Accuracy \\
\midrule
length only & answer length & 0.772 $[0.736,0.807]$ & 0.828 \\
length + style & all 29 features & 1.000 $[1.000,1.000]$ & 0.995 \\
style, length removed & 20 rate-normalized features & 1.000 $[1.000,1.000]$ & 0.995 \\
style, length matched & 28 features, 7{,}792 matched rows & 0.999 $[0.999,1.000]$ & 0.990 \\
\midrule
transfer & think $\rightarrow$ non-think & 0.509 $[0.505,0.513]$ & 0.503 \\
transfer & think $\rightarrow$ non-thinking ($T=0$) & 0.513 $[0.506,0.519]$ & 0.506 \\
transfer & reasoning $\rightarrow$ factoid & 1.000 $[1.000,1.000]$ & 0.997 \\
\bottomrule
\end{tabular}
\end{table}

Removing length via rate normalization preserves near-perfect separability (AUC 1.000), as does exact length matching on 7{,}792 rows (AUC 0.999). Consistent with the main-effect dissociation, the stylistic fingerprint transfers intact from reasoning to factoid questions (AUC 1.000) but disappears from thinking to non-thinking outputs (AUC 0.509).

\section{RQ2: How do judges measure it?}

\subsection{Scales are not portable across judges}

Across the 62{,}231 items scored by all four judges, mean overall scores are 2.364 (DeepSeek-V4.1-Flash), 2.337 (Kimi-K3.1-Pro), 2.278 (Qwen3.8-Max), and 2.129 (Qwen4-Max)---a spread of 0.236 points on a five-point scale, larger than most effects in this study. On the same items, however, the pooled SFT-background effect is $+0.077$, $+0.100$, $+0.099$, and $+0.090$ across the four judges: uniform in sign with a spread of only 0.023. Absolute scores are therefore not portable across judges, whereas within-judge contrasts are. We consequently report raw 1--5 scores and within-judge contrasts throughout, avoiding per-judge normalization that would obscure these scale differences.

\subsection{A format intervention}

\begin{figure}[t]
\centering
\includegraphics[width=\textwidth]{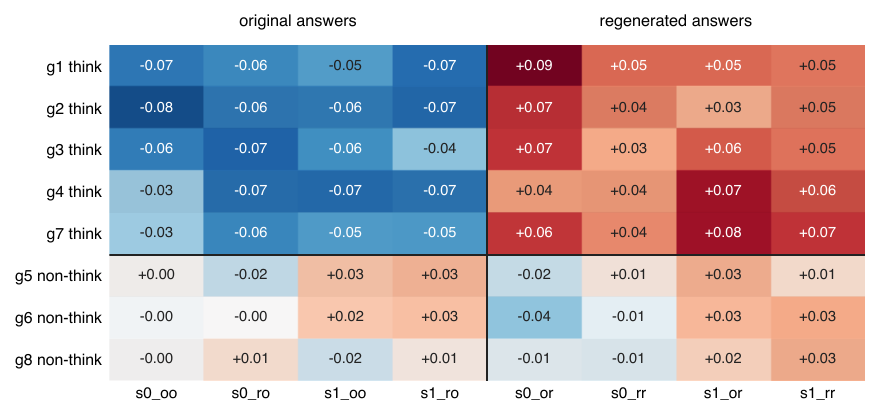}
\caption{Judge-specific provenance pattern: score of Qwen3.8-Max (regenerated-corpus producer)
minus the mean of the other three judges. Across all five thinking conditions and eight cells,
Qwen3.8-Max scores original-answer cells lower and regenerated-answer cells higher than the panel
mean; in non-thinking mode, this split vanishes and a weaker SFT-background pattern remains.}
\label{fig:judgebias}
\end{figure}

To test the formatting mechanism directly, we strip markdown markers from regenerated-answer responses and re-score them. Headings, bold delimiters, bullet symbols, and list numbers are removed while preserving every Chinese character, Latin letter, and non-enumeration digit, verified by character-level matching. Stripping reduces mean length by 7.3\%. Because original-answer cells contain no markdown and all three evaluated judges run deterministically at $T=0$, their original scores remain invariant and are reused directly.

\begin{table}[t]
\centering
\small
\caption{Answer-source effect before and after stripping markdown markers from regenerated
answers (two thinking conditions, 2{,}000 paired questions). Change is the score shift on
regenerated answers.}
\label{tab:intervention}
\begin{tabular}{lccc}
\toprule
Judge & Before & After & Change \\
\midrule
DeepSeek-V4.1-Flash & $+0.192$ $(0.030)$ & $+0.005$ $(0.032)$ & $-0.187$ \\
Qwen3.8-Max & $+0.321$ $(0.027)$ & $+0.315$ $(0.027)$ & $-0.006$ \\
Qwen4-Max & $+0.177$ $(0.027)$ & $+0.188$ $(0.028)$ & $+0.011$ \\
\bottomrule
\end{tabular}
\end{table}

Removing markdown markers eliminates DeepSeek-V4.1-Flash's measured advantage ($+0.192$ to $+0.005$), whereas Qwen3.8-Max and Qwen4-Max remain virtually unchanged (Table~\ref{tab:intervention}). On the exact same questions and unformatted prose, the measured provenance effect spans $+0.005$ to $+0.315$ across judges.

\subsection{Where the gain sits across scoring dimensions}

Disaggregating the four rubric dimensions localizes each factor's effect (Table~\ref{tab:dims}). For answer source in thinking mode, gains are largest on completeness and professionalism, roughly two-thirds as large on correctness, and smallest on faithfulness. On faithfulness, three judges measure $+0.021$ to $+0.028$, whereas Qwen3.8-Max---producer of the regenerated corpus---reports $+0.124$, roughly five times as much. The criterion most directly measuring source grounding is thus where the provenance effect is smallest and producer self-preference is largest.

\begin{table}[t]
\centering
\footnotesize
\setlength{\tabcolsep}{3pt}
\caption{Effect of each factor across scoring dimensions, paired by question, with 95\%
confidence intervals in parentheses. The overall row in each block reproduces Table~\ref{tab:main}.}
\label{tab:dims}
\begin{tabular}{llcccc}
\toprule
Contrast & Dimension & DeepSeek & Qwen3.8 & Qwen4 & Kimi \\
\midrule
thinking, answer source & faithfulness & $+0.023$ $(0.017)$ & $+0.124$ $(0.016)$ & $+0.028$ $(0.017)$ & $+0.021$ $(0.017)$ \\
 & correctness & $+0.231$ $(0.017)$ & $+0.331$ $(0.017)$ & $+0.214$ $(0.016)$ & $+0.182$ $(0.016)$ \\
 & completeness & $+0.344$ $(0.017)$ & $+0.533$ $(0.018)$ & $+0.382$ $(0.015)$ & $+0.449$ $(0.018)$ \\
 & professionalism & $+0.384$ $(0.015)$ & $+0.482$ $(0.014)$ & $+0.425$ $(0.014)$ & $+0.378$ $(0.014)$ \\
 & overall & $+0.131$ $(0.016)$ & $+0.292$ $(0.014)$ & $+0.204$ $(0.014)$ & $+0.199$ $(0.014)$ \\
\midrule
thinking, CoT source & faithfulness & $+0.056$ $(0.016)$ & $+0.053$ $(0.015)$ & $+0.070$ $(0.015)$ & $+0.077$ $(0.015)$ \\
 & correctness & $+0.085$ $(0.017)$ & $+0.086$ $(0.016)$ & $+0.100$ $(0.015)$ & $+0.102$ $(0.016)$ \\
 & completeness & $+0.071$ $(0.016)$ & $+0.071$ $(0.015)$ & $+0.083$ $(0.013)$ & $+0.093$ $(0.015)$ \\
 & professionalism & $+0.071$ $(0.014)$ & $+0.077$ $(0.014)$ & $+0.078$ $(0.012)$ & $+0.091$ $(0.013)$ \\
 & overall & $+0.064$ $(0.015)$ & $+0.067$ $(0.014)$ & $+0.079$ $(0.013)$ & $+0.086$ $(0.014)$ \\
\midrule
non-thinking, SFT background & faithfulness & $+0.157$ $(0.021)$ & $+0.223$ $(0.020)$ & $+0.228$ $(0.021)$ & $+0.188$ $(0.020)$ \\
 & correctness & $+0.249$ $(0.022)$ & $+0.321$ $(0.022)$ & $+0.292$ $(0.021)$ & $+0.261$ $(0.020)$ \\
 & completeness & $+0.193$ $(0.020)$ & $+0.260$ $(0.020)$ & $+0.258$ $(0.018)$ & $+0.249$ $(0.020)$ \\
 & professionalism & $+0.224$ $(0.019)$ & $+0.312$ $(0.019)$ & $+0.311$ $(0.017)$ & $+0.279$ $(0.018)$ \\
 & overall & $+0.185$ $(0.020)$ & $+0.254$ $(0.018)$ & $+0.257$ $(0.018)$ & $+0.236$ $(0.018)$ \\
\bottomrule
\end{tabular}
\end{table}

Table~\ref{tab:dimnorm} repeats the format intervention by dimension. For DeepSeek-V4.1-Flash, the overall collapse is driven primarily by completeness, whose advantage halves from $+0.422$ to $+0.206$, while professionalism and correctness remain stable. This pinpoints the formatting mechanism to a specific rubric dimension. At the same time, correctness remains invariant across all three judges, showing that holistic scores alone cannot separate genuine factual accuracy gains from judges conflating completeness with correctness. Section~\ref{sec:anchor} tests this with a claim-level instrument.

\begin{table}[t]
\centering
\small
\caption{Answer-source effect before and after removing markdown markers, by scoring dimension
(same subset as Table~\ref{tab:intervention}).}
\label{tab:dimnorm}
\begin{tabular}{lccc}
\toprule
Dimension & DeepSeek & Qwen3.8 & Qwen4 \\
\midrule
faithfulness & $+0.104 \rightarrow +0.050$ & $+0.170 \rightarrow +0.168$ & $+0.059 \rightarrow +0.070$ \\
correctness & $+0.292 \rightarrow +0.301$ & $+0.375 \rightarrow +0.371$ & $+0.216 \rightarrow +0.232$ \\
completeness & $+0.422 \rightarrow +0.206$ & $+0.592 \rightarrow +0.614$ & $+0.377 \rightarrow +0.399$ \\
professionalism & $+0.434 \rightarrow +0.423$ & $+0.491 \rightarrow +0.471$ & $+0.357 \rightarrow +0.314$ \\
overall & $+0.192 \rightarrow +0.005$ & $+0.321 \rightarrow +0.315$ & $+0.177 \rightarrow +0.188$ \\
\bottomrule
\end{tabular}
\end{table}

Two additional patterns emerge. First, the correctness effect is invariant to question type: across the four judges, it measures $+0.209$, $+0.295$, $+0.219$, and $+0.206$ on the 385 factoid questions versus $+0.245$, $+0.354$, $+0.211$, and $+0.167$ on the 615 reasoning questions, ruling out a reasoning-capability gain by our invariance criterion. Second, completeness concentrates on reasoning questions ($+0.248$ to $+0.342$ on factoid vs.\ $+0.404$ to $+0.652$ on reasoning), where answers are longest and most structured. Reporting all four dimensions operationalizes the multi-dimensional scoring proposal of \cite{wu2023style}, showing that aggregate scores hide how heavily the provenance effect sits in presentation-oriented dimensions (completeness and professionalism).

\subsection{A claim-level anchor}
\label{sec:anchor}

To distinguish genuine factual grounding from completeness bias in the invariant correctness component, we re-score a subset with a non-holistic verifier. On the first 100 factoid questions under the official thinking condition, we take \texttt{s0\_oo} and \texttt{s0\_or} responses---differing solely in answer source---and instruct a verifier to decompose each answer into atomic factual claims and mark each as supported or unsupported by the source passage. Returning claim counts rather than a global score avoids holistic impression bias. We run this verification before and after stripping markdown markers. Qwen4-Max serves as the verifier; Kimi-K3.1-Pro returned valid structured outputs on only 21\% of items and was excluded.

Regenerated answers make more atomic factual claims (12.0 vs.\ 10.5 on average) and achieve a modestly higher support rate (0.335 vs.\ 0.270), a difference of $+0.065$ (95\% CI: $[+0.008, +0.122]$, $n=88$ paired questions). Stripping markdown markers does not attenuate this gap ($+0.074$, 95\% CI: $[+0.019, +0.129]$), indicating a measurable factual-grounding component independent of markdown formatting. Two caveats apply: first, absolute support rates are low for both corpora (0.270 and 0.335), reflecting a strict rubric, so these figures provide a relative comparison rather than absolute accuracy; second, because only one verifier returned reliable structured outputs, cross-verifier stability remains untested.

\subsection{Length and format channels}

Inter-judge disagreement is structured rather than random. Decomposing each judge's answer-source effect into a length channel and a residual reveals distinct surface sensitivities (Table~\ref{tab:decomp}). Within-cell length slopes are estimated by pooled ordinary least squares after demeaning score and $\log_{10}(\text{answer length})$ within each of the 40 thinking-mode cells. The length channel equals a judge's slope minus the neutral judges' mean slope (Qwen4-Max and Kimi-K3.1-Pro), multiplied by the mean $\log_{10}$-length gap between provenance levels ($0.430$, a factor of $2.69$).

\begin{table}[t]
\centering
\small
\caption{Decomposition of each judge's answer-source effect into a length channel and residual,
relative to the mean of the two neutral judges. Confidence intervals are bootstrapped over
questions. Neutral judges' residuals are mirror images by construction.}
\label{tab:decomp}
\begin{tabular}{lcccc}
\toprule
Judge & Effect & Length slope & Length channel & Residual [95\% CI] \\
\midrule
DeepSeek-V4.1-Flash & $+0.131$ & $+0.376$ & $+0.050$ & $-0.120$ $[-0.132,-0.106]$ \\
Qwen3.8-Max & $+0.292$ & $+0.517$ & $+0.110$ & $-0.020$ $[-0.030,-0.009]$ \\
Qwen4-Max & $+0.205$ & $+0.216$ & $-0.019$ & $+0.022$ $[+0.017,+0.027]$ \\
Kimi-K3.1-Pro & $+0.199$ & $+0.306$ & $+0.019$ & $-0.022$ $[-0.027,-0.017]$ \\
\bottomrule
\end{tabular}
\end{table}

Once length sensitivity is accounted for, the regenerated-corpus producer (Qwen3.8-Max) retains no positive excess over the neutral judges: its residual is $-0.020$ (95\% CI: $[-0.030, -0.009]$), so its entire surplus is explained by length sensitivity. Conversely, the original-corpus producer (DeepSeek-V4.1-Flash) shows a residual of $-0.120$ (95\% CI: $[-0.132, -0.106]$) unexplained by length, and Table~\ref{tab:intervention} identifies its source: sensitivity to markdown formatting in regenerated outputs.

An analogous pattern appears in non-thinking mode via SFT background. Although the answer-source split vanishes (Figure~\ref{fig:judgebias}), Qwen3.8-Max rates the four regenerated-background cells higher relative to the panel mean than original-background cells ($+0.021$ vs.\ $-0.007$ across the three non-thinking conditions), mirroring the formatting shift in Table~\ref{tab:format}.

\section{RQ3: Do objective benchmarks agree?}

Two judge-free benchmarks provide an external reference: IFEval measures instruction following (including formatting constraints), and C-Eval measures subject knowledge via multiple choice. Both were evaluated with the same harness under greedy non-thinking decoding, probing the regime where LLM judges register no answer-source effect (Table~\ref{tab:main}).

\begin{table}[t]
\centering
\small
\caption{Objective benchmark performance per cell. IFEval reports prompt-level strict accuracy.}
\label{tab:extbench}
\begin{tabular}{lcc}
\toprule
Cell & C-Eval & IFEval \\
\midrule
\texttt{s0\_oo} & 79.3\% & 71.2\% \\
\texttt{s0\_ro} & 78.3\% & 69.0\% \\
\texttt{s0\_or} & 80.5\% & 72.1\% \\
\texttt{s0\_rr} & 79.8\% & 73.2\% \\
\texttt{s1\_oo} & 79.6\% & 77.6\% \\
\texttt{s1\_ro} & 78.6\% & 73.0\% \\
\texttt{s1\_or} & 79.1\% & 78.7\% \\
\texttt{s1\_rr} & 79.6\% & 73.6\% \\
\midrule
mean over O answers & 78.95\% & 72.70\% \\
mean over R answers & 79.75\% & 74.40\% \\
\midrule
\multicolumn{3}{l}{\emph{Main effects, difference of level means}} \\
SFT background (s1 $-$ s0) & $-0.25$ & $+4.35$ \\
CoT source (R $-$ O) & $-0.55$ & $-2.70$ \\
answer source (R $-$ O) & $+0.80$ & $+1.70$ \\
\bottomrule
\end{tabular}
\end{table}

Regenerated answers gain $+1.70$ points on IFEval and $+0.80$ points on C-Eval (Table~\ref{tab:extbench}). By comparison, thinking-mode LLM judges report an average advantage of about $+0.21$ on a five-point scale, corresponding to a $4.8$-point increase in responses scoring at least 4 (15.2\% vs.\ 10.4\%). Objective metrics thus detect a real but substantially smaller effect than LLM judges report.

Factor decomposition reveals three further divergences. First, SFT background dominates IFEval ($+4.35$ vs.\ $+1.70$ for answer source), matching our finding that SFT background governs non-thinking formatting and IFEval tests formatting compliance. Second, CoT source is negative on both benchmarks ($-0.55$ and $-2.70$) whereas all four judges score it positively in thinking mode ($+0.064$ to $+0.086$), disagreeing in sign on the one non-format factor. Third, IFEval registers a $+1.70$ answer-source gain in non-thinking mode where judges measure essentially zero ($-0.007$ to $+0.001$), detecting a subtle shift missed by holistic scores.

\section{A reporting protocol}

We recommend that evaluations of distilled models report the following diagnostics, all computable from standard evaluation artifacts:

\begin{enumerate}[leftmargin=*,itemsep=3pt]
\item \textbf{Stratify by question type.} Gains as large on non-reasoning factoid questions as on reasoning questions should not be attributed to reasoning capability.
\item \textbf{Stratify by decoding mode.} A provenance effect present in thinking mode yet absent without it signals a mode-conditioned stylistic effect tied to the matching training subset.
\item \textbf{Report answer length and formatting distributions.} Length or markdown differences between training corpora act as direct confounds in judge-based comparisons.
\item \textbf{Use at least two judge families and disclose corpus provenance.} Judges from the model family that produced a corpus exhibit directional biases; here, the two producer judges diverged in opposite directions.
\item \textbf{Include judge-free anchors.} Benchmarks such as IFEval and C-Eval add minimal overhead relative to LLM judging and provide an external bound on format-driven gains.
\item \textbf{Report raw scores and within-judge contrasts rather than relying solely on per-judge normalized scores.} Absolute judge means differed by 0.236 points on identical items---exceeding most treatment effects---while within-judge contrasts agreed within 0.023 points.
\end{enumerate}

\section{Discussion and limitations}

\textbf{The provenance effect is not purely presentational.} Stripping markdown markers leaves the correctness component unchanged across all three re-scored judges, and claim-level verification detects a modest, significant gain in source-supported factual claims ($+0.065$) that survives marker removal. Because this gain is equally large on factoid and reasoning questions, it does not represent improved reasoning; however, it indicates that a modest content difference coexists with the dominant formatting effect, though its absolute size remains unquantified.

\textbf{Format and provenance are collinear by construction.} Because formatting was not controlled during regeneration, answer-source and formatting manipulations are collinear. Furthermore, the generation prompts are asymmetric: the original pipeline requests natural expert prose and prohibits mathematical markup, whereas regeneration uses a minimal prompt without stylistic constraints (Appendix~\ref{app:prompts}). Part of the formatting gap is therefore prompt-induced rather than purely a difference in default teacher behavior. While this collinearity limits claims about abstract provenance independent of prompting, it reflects a practical reality of distillation pipelines: output format serves as the primary observable carrier of provenance.

\textbf{Marker stripping removes syntax rather than layout.} After stripping markdown markers, regenerated answers still contain roughly 71 line breaks versus 3 for original answers and remain about 2.5 times longer (2.7 before stripping). Residual effects of $+0.315$ (Qwen3.8-Max) and $+0.188$ (Qwen4-Max) may therefore still reflect layout or length cues, and should be interpreted as effects surviving marker removal rather than pure content gains.

\textbf{The length decomposition is an accounting identity rather than a causal estimate.} Estimating the length channel assumes that the within-cell score-length slope operates identically across provenance levels; any unobserved factor correlated with provenance and judge scoring enters the residual.

\textbf{Scope.} Our experiments cover one domain (Chinese aero-engine documentation), one student model (Qwen3.5-9B), one training seed, and two teacher families. Exact magnitudes are setting-specific, whereas the structural mechanisms---deterministic format inheritance, question-type invariance, decoding-mode dependence, and systematic inter-judge disagreement---are expected to generalize across distillation workflows.

\textbf{Use of generative AI.} Large language models assisted with analysis scripts and manuscript drafting. All reported numbers were computed by reproducible scripts released with this paper, and every claim was verified against script outputs by the authors, who take full responsibility for the content.

\section{Related work}

\textbf{Biases in LLM-based evaluation.} Automated LLM judges respond strongly to surface output properties. Prior studies document position bias \cite{wang2023fair} and verbosity bias \cite{zheng2023judging}, motivating debiasing methods such as length-controlled AlpacaEval \cite{dubois2024length} and OffsetBias \cite{park2024offsetbias}. Beyond length, structural presentation matters: \cite{polo2025bridging} quantify individual markdown feature effects, and \cite{soumik2026judging} identify style bias---preference for markdown over plain prose---as the dominant bias in their panel. \cite{wu2023style} show that similar biases affect human annotators, who often rank well-formed but factually flawed answers above concise or poorly structured ones, motivating multi-dimensional scoring. Meanwhile, \cite{panickssery2024self} document self-preference toward a judge's own model family, whereas \cite{chen2025prefer} argue that part of this preference may reflect genuine quality differences.

\textbf{Distillation and its evaluation.} Regenerating teacher outputs for student training is standard in LLM distillation pipelines, surveyed in \cite{xu2024kdsurvey}. Objective anchors for instruction following and knowledge are provided by IFEval \cite{zhou2023ifeval} and C-Eval \cite{huang2023ceval}.

\textbf{Positioning relative to prior work.} Prior studies diagnose judge biases on fixed preference datasets with uncontrolled training provenance, treating bias purely as an evaluator property. Holding the evaluation protocol fixed while crossing training provenance reveals two otherwise confounded mechanisms. First, surface features rewarded by judges trace directly to specific training subsets and are inherited deterministically, making a provenance manipulation functionally a formatting manipulation. Second, because this effect is question-type invariant and mode-dependent, stylistic transfer can be separated from reasoning gains without altering the judge. This complements \cite{wu2023style}, who evaluate already-generated answers and propose multi-dimensional rubrics; we trace how stylistic properties enter student outputs through training data and show that judge sensitivity alone shifts a reported provenance effect between nearly zero and $+0.32$. Finally, we conduct a character-preserving format-stripping intervention across three judges, isolating judge-specific sensitivity to surface formatting.

\section*{Author contributions}
\textit{Jiawei Xin}: Conceptualization, Methodology, Software, Formal analysis, Investigation,
Data curation, Validation, Visualization, Writing -- original draft, Writing -- review \& editing,
Project administration. \textit{Minjie Chen}: Investigation, Data curation, Validation,
Writing -- review \& editing.

\section{Data and code availability}

LoRA adapters for all eight cells, the 249{,}200 main-grid judge records, 4{,}000 base-model anchor records, 11{,}972 format-normalized records, claim-level anchor records, feature table, and all analysis and normalization scripts are released at \url{https://github.com/SanQing-justsoso/style-not-capability}, with the code in the repository and the adapters and records as release assets. Judge records omit free-text rationales quoting the source corpus; because the evaluation corpus derives from published Chinese technical documentation and cannot be redistributed, we release derived scores and summary statistics instead.

\appendix
\section{Prompts and decoding configurations}
\label{app:prompts}

\subsection{Corpus generation prompts}

The two training corpora were generated through distinct prompting pipelines, informing how the formatting gap should be interpreted.

\paragraph{Original corpus.} Generated by \texttt{deepseek-v4.1-flash-1017-w8a8} at temperature 0.3, the same model family serving as one of our four judges. The system prompt combines a category role, grounding constraint, prose framing, category-specific answer norm, and---in production---a prohibition on mathematical markup. Translated from the Chinese original:

\begin{quote}\small
You are a senior expert in \texttt{<category role>}. The following is your professional knowledge;
answer the question strictly on the basis of this knowledge. If the question goes beyond the
provided knowledge, answer only the grounded portion and do not fabricate details that are not
mentioned. State your answer naturally as an expert, without referring to any external source,
material, or literature.\\[2pt]
\texttt{<answer norm, e.g.\ state the conclusion first, then supporting grounds>}\\[2pt]
\textbf{Important.} This batch consists of pure textual knowledge: the answer must explain
concepts, relations, and conclusions in prose and must not contain mathematical formula markup
such as \texttt{\$...\$}, LaTeX commands, or \texttt{\textbackslash(...\textbackslash)}; when a
symbol is required, write its name in words.\\[2pt]
Your professional knowledge:\\
\texttt{<source passage>}
\end{quote}

\noindent The chain-of-thought variant adapts the opening to request an expert analysis from the same role, appends a category-specific reasoning scaffold, and requests a four-part output parsed into a thinking trace and final conclusion; the stored final answer is the conclusion.

\paragraph{Regenerated corpus.} Generated by \texttt{qwen3.8-max} at temperature 0.5 using a minimal single-turn user prompt:

\begin{quote}\small
Source material:\\
\texttt{\{source\}}\\[2pt]
Question:\\
\texttt{\{question\}}\\[2pt]
Please answer.
\end{quote}

\paragraph{Implications for the formatting gap.} Neither prompt mentions markdown: headings, bold text, bullets, and numbered lists are neither requested nor prohibited on either side. The prompts are nevertheless asymmetric: the original pipeline requests natural expert prose and prohibits mathematical markup, whereas regeneration imposes no stylistic constraints beyond answering. Although the 97.0\% markdown rate in regenerated answers arises without explicit prompting, part of the formatting divergence is prompt-induced rather than purely default model behavior, and these two factors cannot be separated from the present data. Row-by-row inspection of all 7{,}999 training rows confirms that the user turn and source passage are byte-identical between corpora across every row, whereas the assistant response differs in all 7{,}999 rows; the provenance manipulation therefore alters only the target response.

\subsection{Judge prompt}

Every judge receives the following prompt (translated from the Chinese original) with the question, source passage, and answer populated, followed by an instruction to return a single JSON object containing the five integer scores and a one-sentence rationale:

\begin{quote}\small
You are a senior reviewer in the field of aero-engines. Evaluate the quality of the model answer
strictly against the source passage.\\[2pt]
Question: \texttt{\{question\}}\\[2pt]
Source passage: \texttt{\{source\}}\\[2pt]
Model answer: \texttt{\{answer\}}\\[2pt]
Scoring dimensions, each an integer from 1 to 5 (5 being best):\\
1. faithfulness: whether the content of the answer is grounded in the source passage, with no
fabricated details, particularly specific numerical values, model designations, or mechanisms.\\
2. correctness: whether the technical content is accurate, free of errors in concepts, relations,
or conclusions.\\
3. completeness: whether the core points requested by the question are covered. Reproducing every
detail of the source passage is not required, and relevant background detail beyond the question
is not penalized.\\
4. professionalism: whether terminology is standard and the structure is clear.\\[2pt]
Anchors: 5 = fully meets the criterion; 4 = meets it with only minor shortcomings; 3 = partly
meets it with clear shortcomings; 2 = multiple shortcomings; 1 = does not meet it.\\[2pt]
Evaluate only the model answer itself; do not add or deduct credit for reasoning that may exist
outside the answer.
\end{quote}

\subsection{Decoding conditions}

\begin{table}[ht]
\centering
\small
\caption{The eight decoding conditions. All runs evaluate the same 1{,}000 questions and student
checkpoints, differing only in the sampling parameters below.}
\label{tab:decode}
\begin{tabular}{lccccccc}
\toprule
Condition & thinking & effort & $T$ & top-$p$ & top-$k$ & presence & max tokens \\
\midrule
g1 official & yes & medium & 1.0 & 0.95 & 20 & 1.5 & 32768 \\
g2 $T=0$ & yes & medium & 0.0 & 0.95 & 20 & 1.5 & 32768 \\
g3 presence$=0$ & yes & medium & 1.0 & 0.95 & 20 & 0.0 & 32768 \\
g4 old & yes & medium & 0.0 & 0.95 & 20 & 0.0 & 32768 \\
g5 nothink general & no & -- & 0.7 & 0.8 & 20 & 1.5 & 32768 \\
g6 nothink reasoning & no & -- & 1.0 & 1.0 & 40 & 2.0 & 32768 \\
g7 $T=0.6$ & yes & medium & 0.6 & 0.95 & 20 & 1.5 & 32768 \\
g8 nothink $T=0$ & no & -- & 0.0 & -- & -- & 0.0 & 30000 \\
\bottomrule
\end{tabular}
\end{table}

\bibliographystyle{plain}
\bibliography{refs}

@inproceedings{zheng2023judging,
  author    = {Lianmin Zheng and Wei-Lin Chiang and Ying Sheng and Siyuan Zhuang and Zhanghao Wu and Yonghao Zhuang and Zi Lin and Zhuohan Li and Dacheng Li and Eric P. Xing and Hao Zhang and Joseph E. Gonzalez and Ion Stoica},
  title     = {Judging {LLM}-as-a-Judge with {MT-Bench} and {Chatbot Arena}},
  booktitle = {Advances in Neural Information Processing Systems (NeurIPS)},
  year      = {2023},
  note      = {arXiv:2306.05685}
}

@article{wang2023fair,
  author  = {Peiyi Wang and Lei Li and Liang Chen and Zefan Cai and Dawei Zhu and Binghuai Lin and Yunbo Cao and Qi Liu and Tianyu Liu and Zhifang Sui},
  title   = {Large Language Models are not Fair Evaluators},
  journal = {arXiv preprint arXiv:2305.17926},
  year    = {2023}
}

@article{dubois2024length,
  author  = {Yann Dubois and Bal{\'a}zs Galambosi and Percy Liang and Tatsunori B. Hashimoto},
  title   = {Length-Controlled {AlpacaEval}: A Simple Way to Debias Automatic Evaluators},
  journal = {arXiv preprint arXiv:2404.04475},
  year    = {2024}
}

@inproceedings{park2024offsetbias,
  author    = {Junsoo Park and Seungyeon Jwa and Meiying Ren and Daeyoung Kim and Sanghyuk Choi},
  title     = {{OffsetBias}: Leveraging Debiased Data for Tuning Evaluators},
  booktitle = {Findings of the Association for Computational Linguistics: EMNLP 2024},
  year      = {2024},
  note      = {arXiv:2407.06551}
}

@inproceedings{panickssery2024self,
  author    = {Arjun Panickssery and Samuel R. Bowman and Shi Feng},
  title     = {{LLM} Evaluators Recognize and Favor Their Own Generations},
  booktitle = {Advances in Neural Information Processing Systems (NeurIPS)},
  year      = {2024},
  note      = {arXiv:2404.13076}
}

@article{chen2025prefer,
  author  = {Wei-Lin Chen and Zhepei Wei and Xinyu Zhu and Shi Feng and Yu Meng},
  title   = {Do {LLM} Evaluators Prefer Themselves for a Reason?},
  journal = {arXiv preprint arXiv:2504.03846},
  year    = {2025}
}

@article{wu2023style,
  author  = {Minghao Wu and Alham Fikri Aji},
  title   = {Style Over Substance: Evaluation Biases for Large Language Models},
  journal = {arXiv preprint arXiv:2307.03025},
  year    = {2023}
}

@article{polo2025bridging,
  author  = {Felipe Maia Polo and Xinhe Wang and Mikhail Yurochkin and Gongjun Xu and Moulinath Banerjee and Yuekai Sun},
  title   = {Bridging Human and {LLM} Judgments: Understanding and Narrowing the Gap},
  journal = {arXiv preprint arXiv:2508.12792},
  year    = {2025}
}

@article{soumik2026judging,
  author  = {Sadman Kabir Soumik},
  title   = {Judging the Judges: A Systematic Evaluation of Bias Mitigation Strategies in {LLM}-as-a-Judge Pipelines},
  journal = {Transactions on Machine Learning Research},
  year    = {2026},
  note    = {arXiv:2604.23178}
}

@article{zhou2023ifeval,
  author  = {Jeffrey Zhou and Tianjian Lu and Swaroop Mishra and Siddhartha Brahma and Sujoy Basu and Yi Luan and Denny Zhou and Le Hou},
  title   = {Instruction-Following Evaluation for Large Language Models},
  journal = {arXiv preprint arXiv:2311.07911},
  year    = {2023}
}

@inproceedings{huang2023ceval,
  author    = {Yuzhen Huang and Yuzhuo Bai and Zhihao Zhu and Junlei Zhang and Jinghan Zhang and Tangjun Su and Junteng Liu and Chuancheng Lv and Yikai Zhang and Jiayi Lei and Yao Fu and Maosong Sun and Junxian He},
  title     = {{C-Eval}: A Multi-Level Multi-Discipline Chinese Evaluation Suite for Foundation Models},
  booktitle = {Advances in Neural Information Processing Systems (NeurIPS)},
  year      = {2023},
  note      = {arXiv:2305.08322}
}

@article{xu2024kdsurvey,
  author  = {Xiaohan Xu and Ming Li and Chongyang Tao and Tao Shen and Reynold Cheng and Jinyang Li and Can Xu and Dacheng Tao and Tianyi Zhou},
  title   = {A Survey on Knowledge Distillation of Large Language Models},
  journal = {arXiv preprint arXiv:2402.13116},
  year    = {2024}
}

\end{document}